\documentclass[11pt,a4paper]{article}
\usepackage[T1]{fontenc}
\usepackage[utf8]{inputenc}
\usepackage{lmodern}
\usepackage[margin=2.5cm]{geometry}
\usepackage{amsmath}
\usepackage{booktabs}
\usepackage{graphicx}
\usepackage[round,authoryear]{natbib}
\usepackage{microtype}
\usepackage[hidelinks]{hyperref}
\usepackage{xurl}
\usepackage[section]{placeins}
\makeatletter\let\inputtable\@@input\makeatother
\hypersetup{pdftitle={Which Correct Answers Survive Quantisation? Paired Evidence from Ukrainian and English Questions in Small GGUF Language Models},pdfauthor={Oleksandr Kholodniak}}

\title{Which Correct Answers Survive Quantisation?\\ Paired Evidence from Ukrainian and English Questions\\ in Small GGUF Language Models}
\author{Oleksandr Kholodniak\\
\small National Aerospace University ``Kharkiv Aviation Institute'', Kharkiv, Ukraine\\
\small \href{mailto:o.o.kholodniak@khai.edu}{o.o.kholodniak@khai.edu} \quad ORCID \href{https://orcid.org/0009-0000-1012-7361}{0009-0000-1012-7361}}
\date{}

\begin{document}
\maketitle

\begin{abstract}
Small open language models are often run locally in quantised form, and a developer who replaces a full-precision
model by a smaller file wants to know which answers will change. This study compares three instruction-tuned models of
3--4 billion parameters (Qwen2.5 3B, Llama 3.2 3B and Gemma 3 4B) at up to six precision levels of the GGUF format on
1,800 Global-MMLU questions asked in both English and Ukrainian, with speed and memory measured on a 16~GB laptop.
Accuracy changed little down to 4 bits, and only one of 12 pre-specified language comparisons of the accuracy change
was significant. Answers that the 16-bit model gave correctly in both languages were, however, lost more often in
Ukrainian: at the default 4-bit level, 18.5\% against 5.5\% for Qwen2.5, 12.3\% against 5.0\% for Llama 3.2 and
11.7\% against 6.1\% for Gemma 3. In a separate exploratory analysis of all questions, standardising answer changes
for the gap between the two best-scoring options at full precision reduced the Ukrainian excess at 4 bits from 12.8 to
4.6 percentage points for Qwen2.5 and from 8.1 to 1.0 for Llama 3.2; for Gemma 3 the difference reversed, from 5.4 to
$-7.2$ points.
Developers should therefore test quantised models on the target language and on the answers they already rely on,
not on aggregate accuracy alone.
\end{abstract}

\section{Introduction}

Quantising the weights of a language model to 3--8 bits makes it small and fast enough to run on a laptop, which keeps
data on the device and removes per-request fees. A widely used file format for such local inference is GGUF, the
format of the llama.cpp project, on which runtimes such as Ollama are built. Evaluations of quantisation usually
report aggregate accuracy, but equal accuracy can hide many answers that change from correct to wrong and back
\citep{dutta2024}. For users of a less-resourced language this matters twice: models are usually less accurate in such
languages before quantisation, and earlier studies found that the effect of quantisation varies across languages
\citep{marchisio2024,marie2025}.

Recent work has narrowed the open question. \citet{john2026} compared 14 models of 7--10 billion parameters on 206
questions aligned across Bavarian, German and English, using the mean token log-likelihood of the complete answer
options, found that 4-bit methods changed 11.9--16.0\% of the
full-precision decisions with changes concentrated on examples where the model was already uncertain, and found no
consistent disadvantage of the regional variety. ML-QuantBench \citep{mlquantbench2026} measures quantised checkpoints
of two models of about 26--27 billion parameters in 30 languages, including Ukrainian. The remaining question addressed
here is narrower: for small GGUF models that fit a 16~GB laptop, (i) does quantisation remove correct Ukrainian answers
more often than the same correct answers in English, and (ii) how much of a Ukrainian excess of changed answers
coincides with the model's weaker separation of the answer options at full precision?

The study contributes (1) paired Ukrainian and English measurements of accuracy, answer changes, speed and memory for 15
GGUF files of three small models, with all outputs public; (2) an exploratory finding that answers correct at full
precision in both languages were lost more often in Ukrainian in all 12 configurations, with eight differences
significant after Holm adjustment; and (3) an exploratory analysis in which standardising for the full-precision gap
between the two best-scoring options reduced the Ukrainian excess of changed answers at 4 bits for two models and reversed it for
the third.

\section{Related work}

Post-training quantisation methods such as GPTQ \citep{frantar2023} and AWQ \citep{lin2024awq} keep accuracy close to
the original at 4--8 bits for large models, and broad evaluations found 8-bit formats nearly lossless and 4-bit formats
somewhat worse, with speed gains that depend on the hardware \citep{kurtic2025}. \citet{dutta2024} showed that
aggregate accuracy understates how many individual answers change. For llama.cpp formats, \citet{kurt2026} compared
3--8-bit levels of an 8-billion-parameter model, and \citet{benazir2025} found on Apple processors that lower precision
does not always run faster. For small models in GGUF, \citet{singh2026saying} found that the most aggressive levels, at
about 2.6 bits per weight, damage knowledge of rare English words, especially in models below 2 billion parameters; for Qwen2.5 3B at Q3\_K\_M,
the rate of correct definitions fell from 0.89 to 0.47 while the English output stayed fluent. For Qwen2.5 3B and Llama 3.2 3B, the two smaller models used here, \citet{movva2026} found that
faithfulness to a given context declined below 5 bits mainly through off-target
responses.

Across languages, \citet{marchisio2024} found that quantisation hurts non-Latin-script languages more than Latin-script
languages on average,
\citet{marie2025} that low-resource translation directions lose more under aggressive quantisation, and
\citet{borgersen2026} no disproportionate loss for Norwegian in a 70-billion-parameter model.
\citet{waskito2026} showed that the language of the calibration data affects low-bit GPTQ models. Closest to this
study, \citet{john2026} found that the decisions changed by 4-bit quantisation were concentrated on examples where the
full-precision model was already uncertain, and \citet{wu2026} modelled decisions changed by quantisation through the
transformation of first-token margins. On the Belebele reading-comprehension test at the GGUF level UD-Q4\_K\_M,
ML-QuantBench \citep{mlquantbench2026} reports 2 of 300 changed answers in Ukrainian and 2 of 300 in English for Qwen3.8-27B and 1 of 300
in Ukrainian against 2 of 300 in English for Gemma 4 26B-A4B.
Ukrainian text needs more tokens than English \citep{petrov2023,ahia2023}, and Ukrainian benchmarks compare models but
not precision levels \citep{paniv2025}. None of these studies reports paired Ukrainian and English answer changes for
small GGUF models together with the speed and memory of the same files.

\section{Materials and methods}

\paragraph{Questions.} Global-MMLU \citep{singh2025} provides the four-option multiple-choice questions of MMLU
\citep{hendrycks2021} in 42 languages, including Ukrainian; each Ukrainian question is a translation of an English
question with the same answer key. From the test split, 300 questions were drawn from each of the six subject
categories (seed 2026, pinned dataset revision), giving 1,800 question pairs. Equal allocation gives each category the
same weight.

\paragraph{Models and precision levels.} Qwen2.5 3B Instruct \citep{qwen2024}, Llama 3.2 3B Instruct
\citep{grattafiori2024,meta2024} and Gemma 3 4B IT \citep{gemma2025} were used as the official builds of the Ollama model
library and run with Ollama 0.34.3. Qwen2.5 and Llama 3.2 were tested at F16 (16-bit floating point, the reference),
Q8\_0 (8-bit) and the llama.cpp ``k-quant'' levels Q6\_K, Q5\_K\_M, Q4\_K\_M and Q3\_K\_M (6 to 3 bits); Gemma 3 was
evaluated at F16, Q8\_0 and Q4\_K\_M. Q4\_K\_M is the level that the runtime installs by
default.

\paragraph{Answering.} Each question was presented with options A--D and an instruction, in the language of the
question, to answer with one letter. The model generated one token with greedy decoding. The answer was the option
letter with the highest log-probability among the 20 most likely first tokens; if no letter was among them, the answer
counted as wrong. The letter log-probabilities were stored for every prompt.

\paragraph{Pre-specified measures.} The protocol, committed before the test runs, defined the accuracy change relative
to F16 in each language and its language difference $D$ (Ukrainian change minus English change), with paired bootstrap
95\% confidence intervals over questions (10,000 resamples) and Holm adjustment of the two-sided bootstrap $p$-values
over the 12 quantised configurations. The share of answers that differ from the F16 answer was reported descriptively.
Speed and memory were measured on an Apple MacBook Pro with an M1 Pro processor and 16~GB of memory, with 30 prompts per
language and generation limited to 128 tokens; medians are reported. The protocol records corrections to the stated
sample and comparison counts. Speed medians exclude two aborted Ukrainian generations for Qwen2.5 at Q3\_K\_M
($n = 28$), and Qwen2.5 at Q5\_K\_M was remeasured because of competing machine load.

\paragraph{Exploratory analyses.} The two analyses below were added after the main results and use only the stored
outputs. First, for each model, the questions answered correctly at F16 in both languages were selected, and the share
of these answers that became wrong at each quantised level was compared between the languages with an exact McNemar
test on the discordant pairs, Holm-adjusted over the 12 configurations. Second, the F16 \emph{margin} of a prompt was
defined as the difference between the two largest letter log-probabilities among the 20 most likely first tokens
(infinite when only one letter appeared and zero when none appeared). The share of changed answers in each language was
compared within five strata of the margin, defined by the quintiles of all 3,600 margins of the model, and the stratum
differences (Ukrainian minus English) were averaged with weights equal to the share of all prompts in each stratum.
Pointwise 95\% percentile intervals use 4,000 question-level bootstrap resamples, keeping both languages of a question
together, fixing the original cutpoints and recomputing the pooled stratum weights in each resample.

\section{Results}

\paragraph{Accuracy.} At F16, all three models answered English questions 10--17 percentage points (pp) more
accurately than Ukrainian ones (Table~\ref{tab:accuracy}). Down to Q4\_K\_M, accuracy changed by at most 1.7~pp in
English and 4.1~pp in Ukrainian, and the language difference $D$ was not significant after Holm adjustment. The only
significant difference was Qwen2.5 at Q3\_K\_M ($D = -21.3$~pp): with the Ukrainian instruction, none of A--D was among
the 20 most likely first tokens for 1,076 of the 1,800 questions, and 511 of the 692 net lost correct Ukrainian answers
came from these questions.

\begin{table}[t]
  \centering
  \caption{Accuracy (\%) by language, language difference of the accuracy change relative to F16, $D$ (pp, with unadjusted
    95\% bootstrap interval) and its Holm-adjusted $p$-value, and the share of answers (\%) that differ from the F16
    answer. EN, English; UK, Ukrainian}
  \label{tab:accuracy}
  \small
  \setlength{\tabcolsep}{3pt}
  \begin{tabular}{@{}llrrlrrr@{}}
    \toprule
    Model & Level & Acc.\ EN & Acc.\ UK & $D$ & $p_{\mathrm{Holm}}$ & Changed EN & Changed UK \\
    \midrule
    \inputtable tables/accuracy.tex 
    \bottomrule
  \end{tabular}
\end{table}

\begin{figure}[t]
  \centering
  \includegraphics[width=\textwidth]{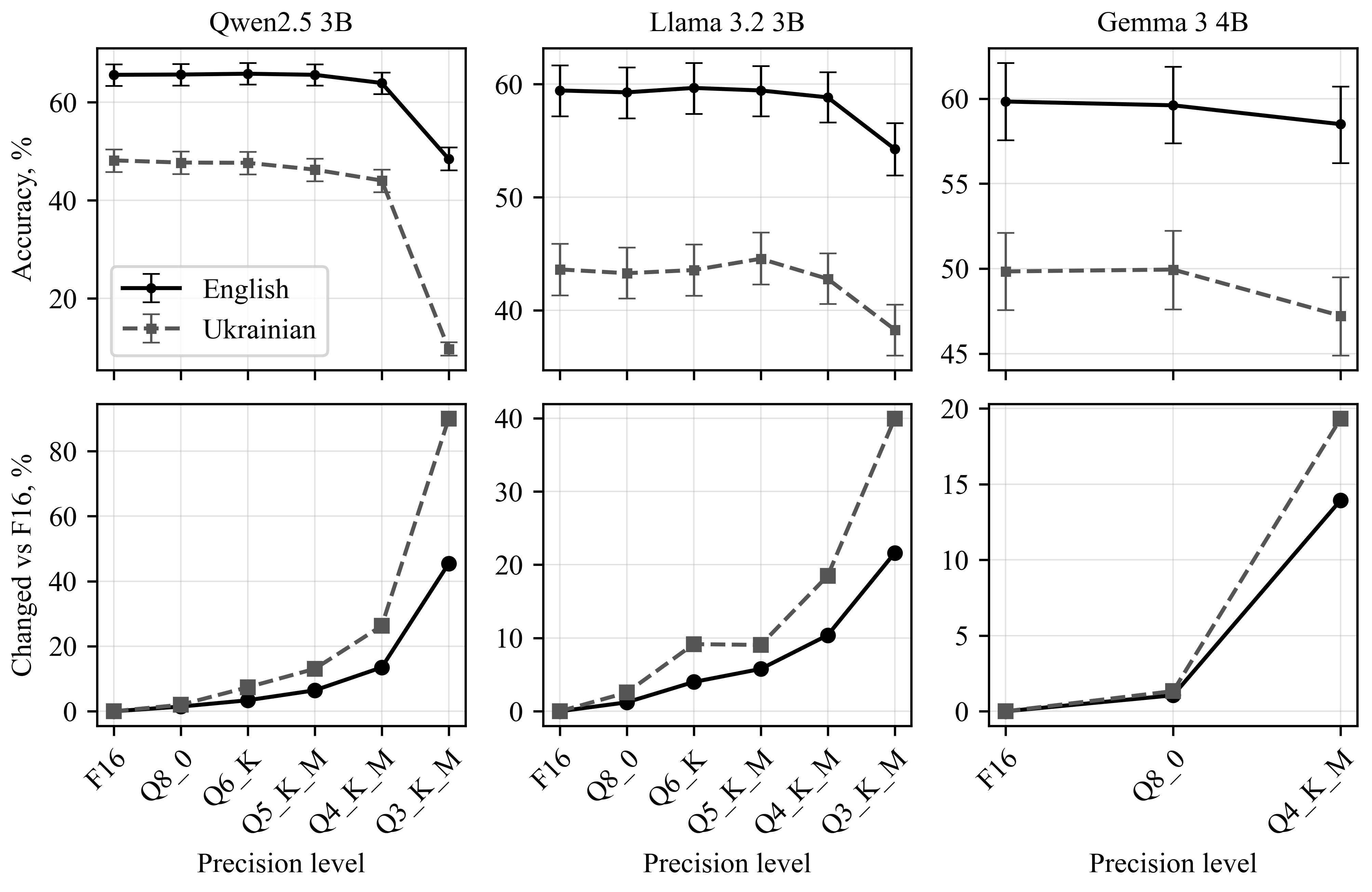}
  \caption{Accuracy with 95\% bootstrap intervals (top) and the share of answers that differ from the F16 answer
    (bottom) by precision level, for English and Ukrainian questions; the vertical scales differ between panels}
  \label{fig:levels}
\end{figure}

\paragraph{Changed answers.} At every quantised level, a larger share of Ukrainian than of English answers differed
from the F16 answer (Table~\ref{tab:accuracy}, Fig.~\ref{fig:levels}); at Q4\_K\_M, the shares were 26.3\% and 13.5\%
for Qwen2.5, 18.5\% and 10.4\% for Llama 3.2 and 19.3\% and 13.9\% for Gemma 3. Changes went in both directions: of
the 473 changed Ukrainian answers of Qwen2.5 at Q4\_K\_M, 187 went from correct to wrong and 113 from wrong to correct,
so the accuracy fell by only 74 answers.

\paragraph{Which correct answers survive.} Table~\ref{tab:kept} restricts the comparison to the questions that the F16
model answered correctly in both languages (602--737 questions per model). At Q4\_K\_M, quantisation removed 18.5\% of
these answers in Ukrainian against 5.5\% in English for Qwen2.5, 12.3\% against 5.0\% for Llama 3.2 and 11.7\% against
6.1\% for Gemma 3; questions lost only in Ukrainian outnumbered those lost only in English by 119 to 27, 64 to 20 and
78 to 37. The difference was significant after Holm adjustment in 8 of the 12 configurations, including Q4\_K\_M for
all three models. Ukrainian losses exceeded English losses in all 12 configurations. Restricting further to prompts whose most likely first token was an option letter in both languages
at both precisions left 707, 595 and 734 questions at Q4\_K\_M and changed these shares by at most 0.3~pp. For
Qwen2.5 at Q3\_K\_M, the Ukrainian losses again reflect the format failure described above.

\begin{table}[t]
  \centering
  \caption{Questions answered correctly at F16 in both languages ($n$), subsequent losses in each language (count and \%), questions lost only in Ukrainian / only in English, and
    the Holm-adjusted exact McNemar $p$-value. Exploratory analysis}
  \label{tab:kept}
  \small
  \begin{tabular}{@{}llrrrrr@{}}
    \toprule
    Model & Level & $n$ & Lost EN & Lost UK & Only UK / only EN & $p_{\mathrm{Holm}}$ \\
    \midrule
    \inputtable tables/kept.tex 
    \bottomrule
  \end{tabular}
\end{table}

\paragraph{Full-precision margin.} The models separated the options less clearly in Ukrainian: the median F16 margin
was 8.0 against 13.4 nats for Qwen2.5, 0.57 against 1.30 for Llama 3.2 and 9.5 against 15.0 for Gemma 3 (Ukrainian
against English). Table~\ref{tab:margin} compares the share of changed answers between the languages before and after
standardising for this margin. At Q4\_K\_M, the Ukrainian excess fell from 12.8 to 4.6~pp (95\% interval 2.1 to 7.1)
for Qwen2.5 and from 8.1 to 1.0~pp ($-1.2$ to 3.0) for Llama 3.2, and for Gemma 3 it changed sign, from 5.4 to
$-7.2$~pp ($-10.2$ to $-4.0$). With three strata the estimates were 4.7, 1.2 and $-7.6$~pp, and with ten they were 4.1, 0.9 and $-3.2$~pp. The
ten-stratum estimate for Gemma 3 is particularly unstable because its highest stratum contains only two Ukrainian
prompts, both with a single available answer letter. At Q3\_K\_M, a clear excess remained for both models
(Table~\ref{tab:margin}).

\begin{table}[t]
  \centering
  \caption{Ukrainian minus English share of answers that differ from the F16 answer (pp): raw, and standardised over
    five strata of the F16 margin between the two best-scoring options, with 95\% bootstrap interval over questions.
    Exploratory analysis}
  \label{tab:margin}
  \small
  \begin{tabular}{@{}llrl@{}}
    \toprule
    Model & Level & Raw & Margin-standardised \\
    \midrule
    \inputtable tables/standardised.tex 
    \bottomrule
  \end{tabular}
\end{table}

\paragraph{Speed and memory.} On the M1 Pro laptop (Table~\ref{tab:speed}), memory fell from 6.3--9.0~GB at F16 to
2.1--3.7~GB at Q4\_K\_M, and Q4\_K\_M generated text fastest for every model (43--54 tokens per second). Lower
precision was not always faster: Q5\_K\_M and Q3\_K\_M generated more slowly than Q4\_K\_M and Q6\_K, in line with
\citet{benazir2025}. Ukrainian prompts needed on average 2.1 times as many tokens as the English ones for Qwen2.5 and
1.4 times for the other two models, and the median time to the first token was longer in Ukrainian; generation rates
differed by less than 1\% between the languages.

\begin{table}[t]
  \centering
  \caption{Speed and memory on an Apple M1 Pro (16~GB): memory of the loaded model (GB), median generation rate
    (tokens per second) and median time to the first token (s) over 30 prompts per language (28 for Ukrainian Qwen2.5
    at Q3\_K\_M)}
  \label{tab:speed}
  \small
  \begin{tabular}{@{}llrrrrr@{}}
    \toprule
    Model & Level & Memory & Tok/s EN & Tok/s UK & First token EN & First token UK \\
    \midrule
    \inputtable tables/speed.tex 
    \bottomrule
  \end{tabular}
\end{table}

\section{Discussion}

The pre-specified accuracy comparison and the answer-level analyses lead to different readings. Aggregate accuracy
provided no significant evidence of differential accuracy degradation at 8--4 bits after multiplicity adjustment. A developer who already relies on a
full-precision model sees a different picture: at the default Q4\_K\_M level, 11.7--18.5\% of the Ukrainian answers that
it gave correctly in both languages were lost, 1.9 to 3.4 times the English rate.

Among all questions, differences in F16 decision margins coincided with substantial differences in answer stability,
in line with \citet{john2026} and \citet{wu2026}. At Q4\_K\_M, the standardised Ukrainian excess remained positive for Qwen2.5,
was compatible with zero for Llama 3.2 and reversed for Gemma 3. At Q3\_K\_M, Qwen2.5 produced an option letter as
its first token for only 7 of 1,800 Ukrainian prompts. This descriptive adjustment compares different sets of questions within margin strata and cannot
establish causality or explain the losses on the jointly correct subset.

Two practical points follow for local Ukrainian use. First, a quantised file should be checked on the target language
and on answers that the full-precision model is known to give correctly, not only on aggregate accuracy. Second, the
full-precision margin, available from one pass of the original model, indicates which questions are likely to change.

The study has clear limits. It covers three models of 3--4 billion parameters, one runtime and one laptop; translated
multiple-choice questions with a one-letter answer, which are sensitive to the answer format and test knowledge
expressed in Ukrainian rather than knowledge of Ukraine; and no free-form generation. The answer-level and margin
analyses were not pre-specified, and the speed comes from one retained measurement session per file.

\section{Conclusions}

Across three small GGUF models, lowering the precision to 8--4 bits changed aggregate accuracy little in both English
and Ukrainian, but removed correct Ukrainian answers 1.9 to 3.4 times as often at Q4\_K\_M as the same correct English answers.
Among all questions, standardising for the full-precision margin between the two best-scoring options reduced the
Ukrainian excess of changed answers at 4 bits for Qwen2.5 and Llama 3.2 and reversed it for Gemma 3. On the tested laptop,
Q4\_K\_M was the fastest level and used 33--41\% of the F16 memory.

\section*{Data and code availability}

The code, all model outputs with letter log-probabilities, and the speed measurements are available at
\url{https://github.com/kholdrex/ukrainian-quantization-eval} (release v1.0.0) and archived at Zenodo
\citep{kholodniak2026quant}. The script that computes Tables~\ref{tab:accuracy}--\ref{tab:speed} from these outputs
is supplied as \texttt{anc/tables.py}. Save it as \texttt{tables.py} in the v1.0.0 repository root and, from that
directory, run
\begin{verbatim}
uv sync --frozen
.venv/bin/python -I tables.py "$PWD" out
\end{verbatim}
The first run downloads the pinned Global-MMLU answer keys.

\bibliographystyle{plainnat}
\bibliography{refs}

\end{document}